\documentclass[10pt,twocolumn,letterpaper]{article}
\usepackage[pagenumbers]{cvpr}
\usepackage{amsmath,amssymb,booktabs,graphicx,xcolor}
\usepackage{pifont}
\usepackage{placeins}
\usepackage{afterpage}
\usepackage[pagebackref,breaklinks,colorlinks,linkcolor=teal,citecolor=teal,urlcolor=teal]{hyperref}
\hypersetup{pdftitle={MOTIF: A Language-Annotated Motion Capture Dataset with Integrated Fingers}}

\newcommand{\cmark}{\ding{51}}
\newcommand{\xmark}{\ding{55}}
\newcommand{\best}[1]{\textbf{#1}}
\newcommand{\up}{\,$\uparrow$}
\newcommand{\down}{\,$\downarrow$}
\newcommand{\hd}[1]{\begin{tabular}[b]{@{}c@{}}#1\end{tabular}}

\definecolor{bodyhml}{RGB}{218,154,126}
\definecolor{bodymotif}{RGB}{69,200,186}
\DeclareRobustCommand{\legenddot}[1]{\textcolor{#1}{\raisebox{-0.12ex}{\large$\bullet$}}}

\makeatletter
\newcommand{\keepcitenum}[1]{\let\MOTIF@num\NAT@num #1\global\let\NAT@num\MOTIF@num}
\makeatother

\title{MOTIF: A Language-Annotated Motion Capture Dataset\\with Integrated Fingers}
\author{Jooyoung Bae$^{1,*}$\quad Kyung-Rok Rho$^{1,*}$\quad Chaeyoung Lee$^{2}$\quad Seong-Woo Kim$^{1,\dagger}$\\
$^{1}$Seoul National University\quad $^{2}$National IT Industry Promotion Agency (NIPA)\\
{\tt\small \href{https://motifdataset.github.io/}{https://motifdataset.github.io/}}\\
{\small $^{*}$Equal contribution. $^{\dagger}$Corresponding author.}}

\begin{document}
\maketitle

\begin{abstract}

Human motion capture datasets, long used in computer graphics and animation, are now essential resources for humanoid robot learning.
By retargeting human motions to the robot and training robots to track them, humanoid robot now can execute diverse natural, human-like motions expanding locomotion, sports, and object interaction. 
Recently motion capture datasets also are actively released to supply humanoid robot learning. 
However, existing human motion datasets are mainly focused to whole-body motion with only sparse category.
In this paper, we present MOTIF dataset, a language-annotated motion capture dataset with integrated fingers. 
MOTIF contains 7,620 motion clips (65.7\,h) with all finger data included. 
To enable usage both of computer animation and humanoid robot learning, we release all motion format including BVH, SMPL-X, and humanoid Unitree G1. 
We describe the problems we found during format conversion and report our solution; rotation repair for BVH to SMPL-X conversion and T-pose continuation for robot retargeting.
We annotate each motion with three language captions which are different for use case. 
MOTIF's motion quality is comparable to State-Of-The-Art baselines for each side of whole-body and finger.
Our rotation repair reduces wrong joint jumps from 7.65 to 2.71 per $10^5$ steps and T-pose continuation lowers the mean wrist orientation error from 8.6$^\circ$ to 1.7$^\circ$ compared to the baseline.
Finally, we show that our dataset is useful for both computer animation and humanoid motion tracking. Motion tracker trained only on MOTIF completes 98.2\% of rollouts on unseen \mbox{BONES-SEED} clips.

\end{abstract}
\section{Introduction}
\label{sec:intro}

Humanoid robots now dance~\cite{kungfubot}, play tennis~\cite{latent}, and ride skateboards~\cite{husky}.
Many such skills are learned by imitating human motion in three stages, in which the motion is captured, retargeted to the robot, and tracked by a policy trained in simulation~\cite{beyondmimic,sonic,omniretarget}.
The motion data therefore bounds what a robot can learn.

\begin{figure}[t]
\centering
\includegraphics[width=\linewidth]{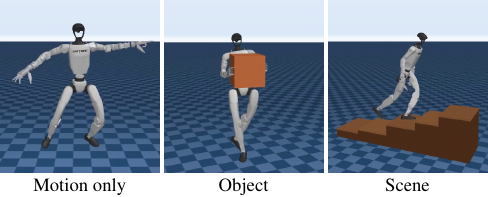}
\caption{\textbf{MOTIF on a Unitree G1 with dexterous hands.} Motion alone, with an object, and in a scene.}
\label{fig:teaser}
\end{figure}

\begin{figure}[t]
\centering
\includegraphics[width=\linewidth]{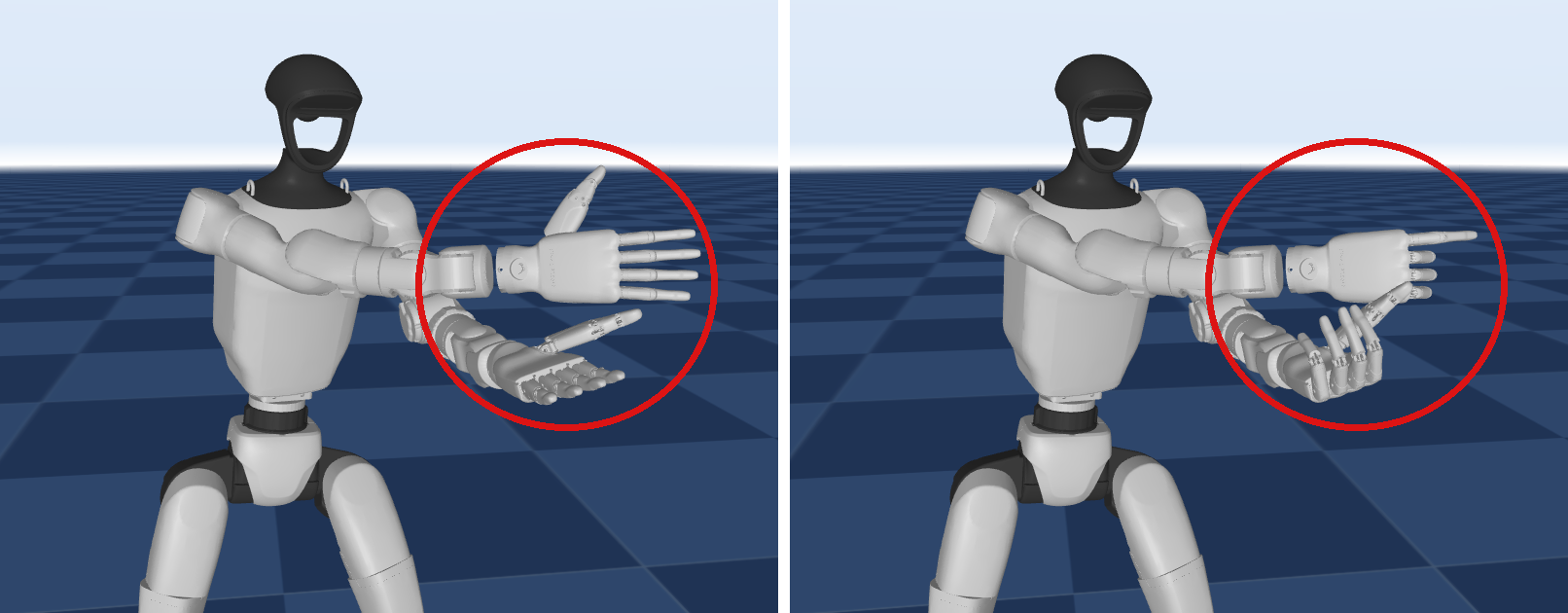}
\caption{\textbf{Finger motion gives a gesture its meaning.} With identical arm movements, two open hands (left) become a finger-gun pose (right) once the fingers move.}
\label{fig:fingers}
\end{figure}

\begin{table*}[t]
\centering
\small
\setlength{\tabcolsep}{4pt}
\begin{tabular*}{\textwidth}{@{\extracolsep{\fill}} l l c c c c l c c}
\toprule
 & \multicolumn{5}{c}{Motion} & \multicolumn{3}{c}{Language} \\
\cmidrule(lr){2-6}\cmidrule(lr){7-9}
Dataset & Source & Hours & \hd{Whole\\body} & Fingers & \hd{Finger motion\\(h)} & Annotation & \hd{Unique\\texts} & \hd{Hand-shape captions\\(\% of hours)} \\
\midrule
\mbox{HumanML3D}~\cite{humanml3d} & Mocap & 28.6 & \cmark & \xmark & 0 & Captions & 40,411 & 1.6 \\
\mbox{Motion-X++}~\cite{motionxpp} & Video & 40.4 & \cmark & \cmark & 36.1 & Captions & 23,522 & 18.3 \\
GRAB~\cite{grab} & Mocap & 3.8 & \cmark & \cmark & 3.8 & Labels & 220 & 0 \\
OakInk2~\cite{oakink2} & Mocap & 7.9 & \xmark & \cmark & 7.4 & Templates & 830 & 0 \\
\mbox{BONES-SEED}~\cite{bones} & Mocap & 144.2 & \cmark & \xmark & 0 & Captions & 22,802 & 2.1 \\
\midrule
\textbf{MOTIF (Ours)} & Mocap & 51.8 & \cmark & \cmark & 34.5 & Captions & 71,277 & 17.0 \\
\bottomrule
\end{tabular*}
\caption{\textbf{Motion datasets with language.} Hours count motion with text in each public release. For the Motion-X++, we only report their new data from video estimation.}
\label{tab:datasets}
\end{table*}

Motion capture datasets have grown in quality, meaning motion free of artifacts such as jitter and floating, and quality affects how robustly a policy tracks the motion~\cite{gmr,phuma}.
They have also grown in diversity, the range of motions they cover, which keeps improving trackers~\cite{sonic,phuma}.
Language and finger motion have received less attention.
A category label does not say how the performer moved, so one often has to replay the clips to choose motions to train on.
Captions let one select motions by text~\cite{habit}.
In robot learning, pre-training a visual representation on human video together with its language descriptions improved manipulation policies~\cite{r3m}.
Humanoids now also carry dexterous hands, and without finger motion a gesture loses its meaning~\cite{motionxpp} (Fig.~\ref{fig:fingers}).

Existing datasets rarely provide all of this (Table~\ref{tab:datasets}).
The captioned motion capture datasets we compare have no finger motion, datasets built to capture the hands mostly record object manipulation in place, and humanoid datasets such as \mbox{BONES-SEED}~\cite{bones} and PHUMA~\cite{phuma} retarget the body only.
\mbox{Motion-X++}~\cite{motionxpp} has language and finger motion, but its public release estimates the body and the hands from video, so both are noisy (Sec.~\ref{sec:exp-datasets}).
To fill this gap, we introduce MOTIF (MOTion with Integrated Fingers).
To our knowledge, it is the first whole-body motion capture dataset that pairs language captions with captured finger motion and releases both the body and the finger motion retargeted to a humanoid robot with dexterous hands.
MOTIF contains 7,620 clips (65.7\,h) of whole-body motion recorded with optical markers, most with finger motion, from locomotion and dance to object interaction (Fig.~\ref{fig:teaser}).
Its 25,992 segments (51.8\,h) carry three captions each.

MOTIF releases the motion in four forms.
These are the captured skeleton (BVH), the SMPL-X body model~\cite{smplx} used by learning methods, the robot motion a tracker learns from, and captions that make the motion searchable.
Each conversion can silently damage the motion.
After conversion to SMPL-X, a joint rotation can flip and stay flipped, visibly twisting a limb.
We repair it using the same joint in other clips (Sec.~\ref{sec:repair}).
In retargeting, the robot's hands follow its wrists, so the wrist orientation must match the human's, and a poor solution for the first frame can persist through the clip.
We keep GMR's orientation targets~\cite{gmr} and start each clip from a T-pose continuation (Sec.~\ref{sec:retarget}).
In captioning, an LLM misses the hands in a whole-body render and describes images one by one, so we caption in two stages from hand renders and phases of the motion (Sec.~\ref{sec:captioning}).

MOTIF adds language and finger motion to whole-body motion capture.
Its body floats as rarely as that of \mbox{BONES-SEED}, its arms vary the most among the datasets we compare, and its fingers jitter less than one fifth as much as \mbox{Motion-X++}'s.
Its captions name a hand shape in 17\% of captioned hours, against 1.6\% and 2.1\% for \mbox{HumanML3D}~\cite{humanml3d} and \mbox{BONES-SEED}.
Our retargeting lowers the mean wrist orientation error to 1.7$^\circ$, against 8.6$^\circ$ for GMR, and a tracker trained on MOTIF completes 98.2\% of rollouts on unseen \mbox{BONES-SEED} clips.
Our contributions are as follows:
\begin{itemize}
\item MOTIF, a whole-body motion capture dataset with finger motion and captions, released as BVH, as SMPL-X, and retargeted to a humanoid with dexterous hands.
\item Rotation repair, retargeting from a T-pose continuation, and two-stage captioning, which solve the problems that the conversions raised.
\item Experiments on MOTIF's motion and captions, on rotation repair and retargeting, and on text-to-motion generation and humanoid motion tracking from its body motion.
\end{itemize}

\section{Related Work}
\flushbottom
\label{sec:related}

\subsection{Human Motion Datasets}
\label{sec:rw-data}

KIT-ML~\cite{kitml} was the first public dataset to pair captured motion with sentences.
AMASS~\cite{amass} then unified many motion capture datasets in one body model, and \mbox{HumanML3D}~\cite{humanml3d} captioned clips from it and became the standard benchmark for text-to-motion generation~\cite{t2mgpt,mdm}.
KIT-ML and \mbox{HumanML3D} represent the body only.
Many motion and text datasets followed, and the largest reach their scale by estimating motion from web video.
\mbox{Motion-X++}~\cite{motionxpp} adds the hands, mostly estimated in this way, and MotionMillion~\cite{motionmillion} grows further, but video estimates are noisier than marker-based capture.
In parallel, GRAB~\cite{grab} and OakInk2~\cite{oakink2} captured the hands with optical motion capture during object manipulation, mostly performed in place and described with labels or task templates.

Once trackers made human motion a training resource for humanoids~\cite{h2o,kungfubot,beyondmimic,sonic}, datasets were built for them.
Humanoid-X~\cite{humanoidx} pairs motion estimated from internet video with text, and PHUMA~\cite{phuma} filters such video motion and motion capture for physical reliability before retargeting it.
\mbox{BONES-SEED}~\cite{bones} captures motion in a studio and releases descriptions and G1 retargets.
None of these datasets for humanoids has finger motion, and the fingers of \mbox{BONES-SEED} keep one fixed pose.

\subsection{Humanoid Motion Retargeting}
\label{sec:rw-retarget}

Retargeting maps human motion onto a robot with different proportions and joints, usually by solving inverse kinematics frame by frame.
Robot hands are retargeted separately, from vectors between the wrist and the fingertips~\cite{anyteleop,dexretargeting}, and attached to the wrist link, so the wrist orientation orients the whole hand.
Most methods match the positions of body keypoints or of an interaction mesh~\cite{h2o,phuma,omniretarget}, and the positions of the elbow and the wrist do not fix how the hand turns about the forearm.
GMR~\cite{gmr} also matches link orientations.
GMR solves each frame starting from the solution of the previous frame.
When the first pose is far from the configuration the solver starts from, a poor first solution can persist through the clip.
We keep the orientation targets of GMR and solve the first frame along a T-pose continuation (Sec.~\ref{sec:retarget}).

\section{The MOTIF Dataset}
\label{sec:dataset}

This section describes how MOTIF was captured, what it contains, how its segments are captioned and split, and what is released.

\noindent\textbf{Capture.}
MOTIF was recorded at the Metaverse Hub in Pangyo, South Korea, with 40 Vicon Vero~2.2 optical motion capture cameras.
The studio reconstructs passive reflective markers over a capture area of about $12\,\mathrm{m}\times6\,\mathrm{m}$ with the Vicon Shogun Live and Post workflow.
Both the body and the fingers are captured optically, and each clip is exported as BVH at 60\,Hz.
Each clip is then converted to the neutral SMPL-X body model~\cite{smplx} at 30\,Hz, which stores the root rotation and translation, 21 local body rotations, and 15 local rotations for each hand.

\begin{figure*}[t]
\centering
\includegraphics[width=\textwidth]{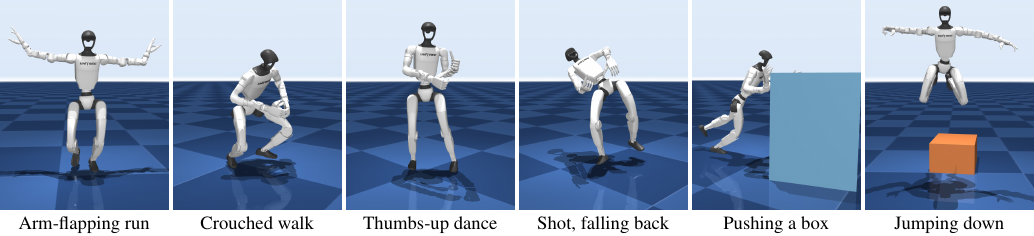}
\caption{\textbf{Motions in MOTIF retargeted to the G1.} One frame from each of six clips.}
\label{fig:examples}
\end{figure*}

\noindent\textbf{Contents.}
MOTIF contains 7,620 clips, 65.7\,h in total, with a median clip length of 17.7\,s.
The motions span walking and running variations, dance, acting, everyday activities, sitting and lying down, and interaction with objects and scenes (Fig.~\ref{fig:teaser} and Fig.~\ref{fig:examples}).
The fingers move in 7,017 of the 7,620 clips.

\noindent\textbf{Captions and splits.}
We cut 25,992 segments of 2 to 10\,s (51.8\,h) from these clips and caption each segment with a multimodal LLM in two stages (Sec.~\ref{sec:captioning}).
Each segment carries three English captions.
A short caption requests the motion as a user would type it, a detailed caption adds the likely situation and, where one stands out, a hand shape, and a plain caption states only the visible movement.
The segments are split into training, validation, and test splits (Table~\ref{tab:release}).
Clips from the same recording take stay in one split, so that no test segment is cut from a take seen in training.

\begin{table}[t]
\centering
\small
\setlength{\tabcolsep}{3pt}
\begin{tabular*}{\columnwidth}{@{\extracolsep{\fill}} l l l}
\toprule
Data & Format & Amount \\
\midrule
Capture & BVH, 60\,Hz & 7,620 clips, 65.7\,h \\
Body model & SMPL-X, 30\,Hz & 7,620 clips \\
Robot & \begin{tabular}[c]{@{}l@{}}Unitree G1 with\\Inspire hands, 30\,Hz\end{tabular} & \begin{tabular}[c]{@{}l@{}}3 retargets per clip:\\Ours, GMR, OmniRetarget\end{tabular} \\
Captions & 3 per segment & 25,992 segments, 2--10\,s \\
Splits & Train / val / test & 20,902 / 1,209 / 3,881 \\
\bottomrule
\end{tabular*}
\caption{\textbf{MOTIF release by processing stage.} Every clip is released at each stage, and every segment carries three captions.}
\label{tab:release}
\end{table}

\noindent\textbf{Release.}
Every clip is released as BVH, as SMPL-X, and as G1 retargets by our method, by GMR~\cite{gmr}, and by OmniRetarget~\cite{omniretarget}.
A robot pose holds 60 values, seven for the floating root, 29 for the body joints, and 24 for the joints of the two Inspire hands, including their coupled joints.
MOTIF is released for research under the CC BY-NC 4.0 license.

\section{Method}
\label{sec:method}

\begin{figure*}[t]
\centering
\includegraphics[width=\textwidth]{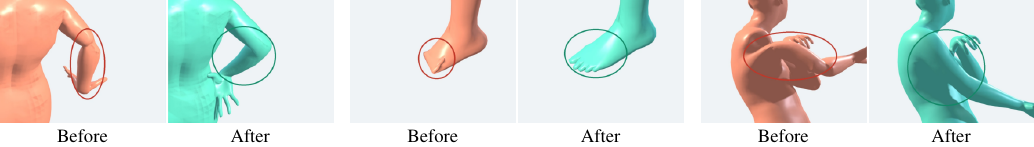}
\caption{\textbf{Rotation repair.} The same frame of three clips before (salmon) and after (turquoise) repair.}
\label{fig:repair}
\end{figure*}
\begin{figure*}[t]
\centering
\includegraphics[width=\textwidth]{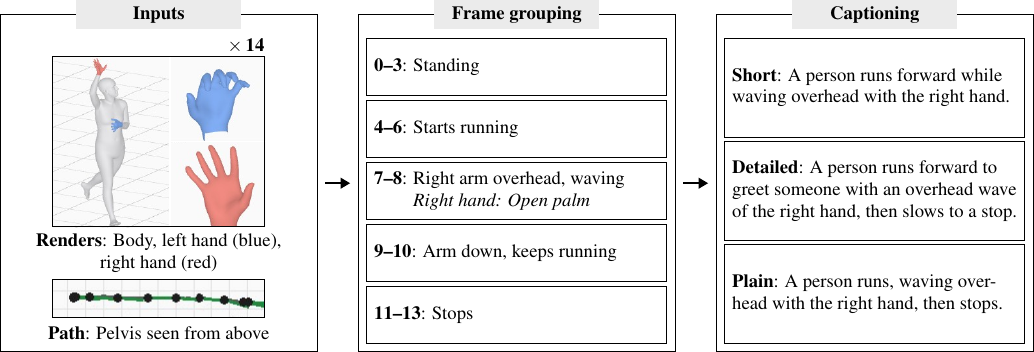}
\caption{\textbf{Two-stage captioning.} From renders of a segment at 14 instants and its pelvis path, the observation stage groups the frames into phases (abridged here). The description stage then writes three captions from these observations, without the images.}
\label{fig:caption}
\end{figure*}

A humanoid learns from human motion through a chain of conversions.
The captured skeleton (BVH) is converted to the SMPL-X body model, on which retargeting and text-to-motion methods operate.
The SMPL-X motion is retargeted to the robot, and it is described in language so that it can be found and generated from text.
Each conversion raised a problem that the next step would have inherited.
This section describes each problem and our solution, for the conversion to SMPL-X (Sec.~\ref{sec:repair}), retargeting to the G1 (Sec.~\ref{sec:retarget}), and captioning (Sec.~\ref{sec:captioning}).

\subsection{Temporal Rotation Outlier Correction Repair}
\label{sec:repair}

After the conversion to SMPL-X, we found clips in which the rotation of one joint jumps within a single frame to a distant rotation and stays there, so that a limb is visibly twisted (Fig.~\ref{fig:repair}).
We attribute these jumps to marker correspondences that stay wrong for part of a take.
Joint position changes are subtle on the BVH skeleton but visible on the SMPL-X body. GMR is particularly sensitive to frame-to-frame jitter because it retargets each frame independently. Since any retargeting method can transfer errors in the source motion to the robot, we repair the SMPL-X motion before retargeting.
Our repair changes about 8\% of the clips.

The repair is hard because the clip alone does not tell which side of a jump is wrong.
A joint may turn into a wrong rotation and come back, or start in a wrong rotation and turn into the right one.

Two common remedies work within one clip.
Temporal interpolation with spherical linear interpolation (SLERP)~\cite{shoemake} replaces the frames around a jump by interpolating between the rotations on either side, so it assumes that both sides are right.
A learned pose prior such as NRDF~\cite{nrdf} projects a pose toward the plausible poses it has learned, one pose at a time, so it has no notion of a jump.
In our test it edits 400 clips yet leaves the rate of joint jumps in the retargeted robot motion almost unchanged (Sec.~\ref{sec:exp-steps}).

Our key insight is that other clips show which rotations a joint normally takes, so a wrong rotation is one that the same joint seldom takes elsewhere.
We therefore find the jumps in time and judge each side of a jump by how often the same joint takes that rotation in other clips.
Because each side is compared with other clips rather than with the rest of its own clip, the repair does not assume that a clip starts correctly.

\noindent\textbf{Detecting jumps.}
Let $R_{j,t}\in SO(3)$ be the local rotation of joint $j$ at frame $t$ of a clip.
We compare rotations by their geodesic angle
\begin{equation}
\angle(R,R') = \arccos\!\Big(\tfrac{\operatorname{tr}(R^{\top}R')-1}{2}\Big),
\label{eq:angle}
\end{equation}
the angle of the rotation that takes $R$ to $R'$.
With the frame-to-frame step $\delta_{j,t}=\angle(R_{j,t-1},R_{j,t})$, we flag the trajectory of joint $j$ and cut it at
\begin{equation}
\mathcal C_j = \{\,t : \delta_{j,t}\ge\tau_{\text{cut}}\,\}
\quad\text{if}\quad \max_t \delta_{j,t}\ge\tau_{\text{jump}} .
\label{eq:jump}
\end{equation}
A strict threshold $\tau_{\text{jump}}=90^\circ$ decides whether a trajectory is examined at all, and a looser one, $\tau_{\text{cut}}=60^\circ$, places the cuts within it.
The cuts divide the trajectory into spans.
We treat the error as a constant rotation offset over a span, which is what the correction in Eq.~\eqref{eq:correct} removes.

\noindent\textbf{Cross-motion support.}
We summarize each side of a cut by the medoid $\bar R$ of a short window of rotations next to the cut, the member of the window with the smallest summed angle to the others.
A medoid is a real pose of the clip and is less affected by the transition frames at the jump.
The prior $\mathcal P_j$ holds the rotations of joint $j$ sampled every tenth frame from other clips, and the support of a medoid is
\begin{equation}
s_j(\bar R) = \frac{1}{|\mathcal P_j|}\sum_{P\in\mathcal P_j}\mathbf 1\!\left[\angle(\bar R,P)\le\varepsilon\right],
\label{eq:support}
\end{equation}
the share of the prior within $\varepsilon=20^\circ$ of it.
We compute support only on flagged trajectories, because a rare rotation on its own can be valid.
It becomes suspicious when the joint reaches it through a jump.

\noindent\textbf{Decision and correction.}
At each cut, the better-supported side is trusted when its support is at least twice that of the other side and higher by at least 0.5 percentage points.
The repair processes only clips in which the trusted side of at least one cut is the side after it.
A span used as the reference must itself have a support of at least 2\%, and spans without such a reference are left unchanged, to protect rare but valid poses.
An unsupported span $U$ with medoid $\bar R_U$ is then rotated as a whole onto the nearest trusted span, whose medoid at the cut is $\bar R_T$:
\begin{equation}
R'_{j,t} = \bar R_T\,\bar R_U^{\top}\,R_{j,t},\qquad t\in U.
\label{eq:correct}
\end{equation}
Since $R'^{\top}_{j,t}R'_{j,t'}=R^{\top}_{j,t}R_{j,t'}$, relative rotations within the span are preserved and only its offset is removed.
The corrected boundaries are then blended over up to five frames with SLERP.
The captured motion has no ground-truth rotations, so we cannot measure whether a repaired span matches the performed motion.
The design limits wrong repairs instead, since it changes a span only when the other side is clearly better supported.

\subsection{Retargeting with T-Pose Continuation}
\label{sec:retarget}

Since the wrist link orients the whole hand (Sec.~\ref{sec:rw-retarget}), we build on GMR~\cite{gmr}, which matches link orientations, and add a T-pose continuation for the first frame and a posture cost over the clip.

\noindent\textbf{Framewise solver.}
Let $\mathbf q$ be the G1 configuration, a floating root and 29 joints, and $\mathcal M$ the set of mapped pairs $(i,b)$ of a human body part $i$ and a robot link $b$.
GMR scales the human pose to the robot and obtains target positions $\hat{\mathbf p}_i$ and orientations $\hat R_i$, and forward kinematics gives the robot's $\mathbf p_b(\mathbf q)$ and $R_b(\mathbf q)$.
Each frame is solved in two passes \mbox{$k\in\{1,2\}$},
\begin{equation}
\begin{split}
\min_{\mathbf q}\;&\sum_{(i,b)\in\mathcal M} w^{R,k}_{b}\big\|\log\!\big(\hat R_i^{\top}R_b(\mathbf q)\big)\big\|^2\\
+&\sum_{(i,b)\in\mathcal M^{(k)}} w^{p,k}_{b}\big\|\hat{\mathbf p}_i-\mathbf p_b(\mathbf q)\big\|^2,
\end{split}
\label{eq:gmr}
\end{equation}
subject to the joint limits $\mathbf q^-\le\mathbf q\le\mathbf q^+$, where $w^{R,k}_b$ and $w^{p,k}_b$ are the per-link weights of pass $k$, $\log(\cdot)$ maps a rotation matrix to its axis-angle vector, $\mathcal M^{(1)}\subset\mathcal M$ holds the hands and feet, and $\mathcal M^{(2)}=\mathcal M$.
Each pass is solved by damped differential inverse kinematics, whose local step is
\begin{equation}
\min_{\delta}\ \big\|W(J\delta-e)\big\|_2^2+\mathcal R(\delta),
\label{eq:dik}
\end{equation}
where $e$ stacks the pose errors of Eq.~\eqref{eq:gmr}, $J$ maps a configuration increment $\delta$ to link motion, $W$ weights translation and rotation, and the regularizer $\mathcal R$ bounds the step together with the joint limits.
The step is added to $\mathbf q$ and repeated until convergence.
Frame $t$ starts from the solution of frame $t-1$, and the first frame starts from the robot's default configuration $\mathbf q_{\text{def}}$.

\noindent\textbf{First-frame sensitivity.}
Each step of Eq.~\eqref{eq:dik} is local, so the first frame converges to a solution near $\mathbf q_{\text{def}}$.
When the first captured pose is far from it, for instance crouched or asymmetric, this solution can be poor, with a heading error of tens of degrees.
Every later frame starts from the previous solution and sees only a small change of target, so the error can persist through the clip.
Repeating the solve for the first frame, as GMR does five times, does not remove the error (Sec.~\ref{sec:exp-steps}).

%
  \afterpage{\begin{table}[t]
\centering
\small
\setlength{\tabcolsep}{3pt}
\begin{tabular*}{\columnwidth}{@{\extracolsep{\fill}} l l c c c}
\toprule
 & & Floating & \multicolumn{2}{c}{APD (cm)\up} \\
\cmidrule(lr){4-5}
Dataset & Source & (\%)\down & Body & Arms \\
\midrule
\mbox{HumanML3D}~\cite{humanml3d} & Mocap & 4.7 & 100 & 62 \\
\mbox{BONES-SEED}~\cite{bones} & Mocap & 2.6 & 99 & 60 \\
\mbox{Motion-X++}~\cite{motionxpp} & Video & 15.5 & \best{124} & 64 \\
\midrule
\textbf{MOTIF (Ours)} & Mocap & \best{2.3} & 106 & \best{70} \\
\bottomrule
\end{tabular*}
\caption{\textbf{Quality and diversity of body motion.} APD on pelvis-centered joint positions.}
\label{tab:body}
\end{table}
\begin{table}[t]
\centering
\small
\setlength{\tabcolsep}{3pt}
\begin{tabular*}{\columnwidth}{@{\extracolsep{\fill}} l l c c}
\toprule
 & & Jitter & APD \\
Dataset & Source & ($^{\circ}$)\down & (cm)\up \\
\midrule
\mbox{Motion-X++}~\cite{motionxpp} & Video & 1.45 & \best{1.52} \\
GRAB~\cite{grab} & Mocap & 0.18 & 1.15 \\
OakInk2~\cite{oakink2} & Mocap & \best{0.07} & 1.25 \\
\midrule
\textbf{MOTIF (Ours)} & Mocap & 0.27 & 1.27 \\
\bottomrule
\end{tabular*}
\caption{\textbf{Quality and diversity of finger motion.} APD on finger joint positions in the wrist frame.}
\label{tab:fingers}
\end{table}
  \afterpage{\begin{table}[t]
\centering
\small
\setlength{\tabcolsep}{1pt}
\begin{tabular*}{\columnwidth}{@{\extracolsep{\fill}} l c c c c c}
\toprule
 & Texts & Words & Unique & Hand-shape & \\
 & per & per & texts & captions & Finger \\
Dataset & motion & text & (\%)\up & (\% of hours)\up & motion \\
\midrule
\mbox{HumanML3D}~\cite{humanml3d} & 3 & 12.4 & \best{92.5} & 1.6 & \xmark \\
\mbox{BONES-SEED}~\cite{bones} & 4 & 12.9 & 8.0 & 2.1 & \xmark \\
\midrule
\textbf{MOTIF (Ours)} & 3 & 14.5 & 91.4 & \best{17.0} & \cmark \\
\bottomrule
\end{tabular*}
\caption{\textbf{Captions of motion capture datasets with whole-body motion.}}
\label{tab:captions}
\end{table}
\begin{table}[t]
\centering
\small
\setlength{\tabcolsep}{3pt}
\begin{tabular*}{\columnwidth}{@{\extracolsep{\fill}} l c c c}
\toprule
 & Edited & Jerk & Jumps \\
SMPL-X input & clips & (rad/s$^3$)\down & (per $10^5$ steps)\down \\
\midrule
Uncorrected & 0 & 2,581 & 7.65 \\
Temporal SLERP & 541 & 2,240 & 3.66 \\
NRDF~\cite{nrdf} & 400 & 2,579 & 7.62 \\
\midrule
\textbf{Ours} & 636 & \best{2,168} & \best{2.71} \\
\bottomrule
\end{tabular*}
\caption{\textbf{Rotation repair.} GMR on the 786 clips whose SMPL-X input at least one repair variant changes.}
\label{tab:repair}
\end{table}
             \begin{table*}[t]
\centering
\small
\setlength{\tabcolsep}{3pt}
\begin{tabular*}{\textwidth}{@{\extracolsep{\fill}} l c c c c c c c}
\toprule
 & Root & & Wrist & Link & Joint & & \\
 & XY & Heading & rot. & rot. & pos. & Skate & Jerk \\
Method & (cm)\down & ($^{\circ}$)\down & ($^{\circ}$)\down & ($^{\circ}$)\down & (cm)\down & (cm/s)\down & (rad/s$^3$)\down \\
\midrule
GMR~\cite{gmr} & 2.11 & 26.14 & 8.64 & 21.85 & 14.16 & 11.35 & 1,136 \\
OmniRetarget~\cite{omniretarget} & 4.68 & 6.92 & 47.99 & 29.82 & \best{7.39} & \best{7.13} & \best{474} \\
\midrule
\textbf{Ours} & \best{1.35} & \best{5.01} & \best{1.70} & \best{9.33} & 9.72 & 8.75 & 876 \\
\bottomrule
\end{tabular*}
\caption{\textbf{Retargeting error over whole clips.} Means over all 7,620 clips against the repaired SMPL-X, finger joints excluded.}
\label{tab:retarget}
\end{table*}
  \afterpage{\begin{table}[t]
\centering
\small
\setlength{\tabcolsep}{2.5pt}
\begin{tabular*}{\columnwidth}{@{\extracolsep{\fill}} l c c c c c}
\toprule
 & & Bone & Link & Root & Joint \\
 & Heading & dir. & rot. & pos. & pos. \\
Method & ($^{\circ}$)\down & ($^{\circ}$)\down & ($^{\circ}$)\down & (cm)\down & (cm)\down \\
\midrule
GMR~\cite{gmr} & 26.40 & 20.71 & 23.79 & 2.70 & 13.52 \\
OmniRetarget~\cite{omniretarget} & 4.49 & 12.95 & 30.68 & 13.20 & \best{8.31} \\
GMR, 64 starts & 9.57 & 12.12 & 11.83 & \best{1.56} & 8.99 \\
\midrule
\textbf{Ours} & \best{2.89} & \best{10.77} & \best{7.86} & 1.62 & 9.02 \\
\bottomrule
\end{tabular*}
\caption{\textbf{Retargeting error at the first frame.} Means over all 7,620 clips, finger joints excluded.}
\label{tab:firstframe}
\end{table}
  \afterpage{\afterpage{\keepcitenum{\suppressfloats[t]\figtexttomotion\begin{table}[t]
\centering
\small
\setlength{\tabcolsep}{1.5pt}
\begin{tabular*}{\columnwidth}{@{\extracolsep{\fill}} l c c c c}
\toprule
 & \multicolumn{2}{c}{MOTIF} & \multicolumn{2}{c}{\mbox{BONES-SEED}} \\
\cmidrule(lr){2-3}\cmidrule(lr){4-5}
 & Completion & Norm. & Completion & Norm. \\
Tracker & (\%)\up & return\up & (\%)\up & return\up \\
\midrule
LAFAN1 tracker~\cite{lafan1} & 64.7 & 0.487 & 95.3 & 0.817 \\
SONIC~\cite{sonic} & 61.5 & 0.504 & \best{98.6} & \best{0.878} \\
\midrule
\textbf{Ours} & \best{96.0} & \best{0.834} & 98.2 & 0.875 \\
\bottomrule
\end{tabular*}
\caption{\textbf{Motion tracking on the Unitree G1.} Ours is trained on MOTIF only, and all trackers run in Isaac Lab.}
\label{tab:tracking}
\end{table}
}}}}}}
\noindent\textbf{T-pose continuation.}
Let $\mathbf x_t=(\boldsymbol\phi_t,\boldsymbol\theta_t,\boldsymbol\gamma_t)$ be the root orientation, body pose, and root translation of SMPL-X frame $t$, and $(\boldsymbol\phi_{\mathrm{tp}},\mathbf 0)$ the root orientation and body pose of the T-pose.
We prepend $K$ virtual targets, for $k=0,\dots,K-1$ and $\alpha_k=k/K$,
\begin{equation}
\tilde{\mathbf x}_k=\big((1-\alpha_k)\boldsymbol\phi_{\mathrm{tp}}+\alpha_k\boldsymbol\phi_0,\;\alpha_k\boldsymbol\theta_0,\;\boldsymbol\gamma_0\big),
\label{eq:tpose}
\end{equation}
whose axis-angle parameters move linearly from the T-pose to the first captured pose while the root stays at its first position.
The T-pose is upright and faces forward, as $\mathbf q_{\text{def}}$ does, and each later target differs only slightly from the one before.
The solver starts from $\mathbf q_{\text{def}}$ at $\tilde{\mathbf x}_0$, follows the sequence $\tilde{\mathbf x}_0,\dots,\tilde{\mathbf x}_{K-1},\mathbf x_0,\mathbf x_1,\dots$, with the same five calls on its first target, and discards the first $K$ solutions.
The solve for $\mathbf x_0$ thus starts from the solution of a nearby target.
We use $K=10$.
Over the rest of the clip, a soft posture cost added to Eq.~\eqref{eq:gmr} keeps the robot's joint positions close to those of the previous solved frame.

\noindent\textbf{Fingers.}
Following AnyTeleop~\cite{anyteleop} as implemented in dex-retargeting~\cite{dexretargeting}, we transfer the fingers to the Inspire hands by matching wrist-to-fingertip vectors,
\begin{equation}
\min_{\mathbf q^{\mathrm{hand}}_t}\sum_{f=1}^{5}\big\|\eta\,\mathbf v^{h}_{f,t}-\mathbf v^{r}_{f}(\mathbf q^{\mathrm{hand}}_t)\big\|^2+\lambda\big\|\mathbf q^{\mathrm{hand}}_t-\mathbf q^{\mathrm{hand}}_{t-1}\big\|^2,
\label{eq:hand}
\end{equation}
where $\mathbf v^{h}_{f,t}$ is the vector from the human wrist to fingertip $f$, scaled by $\eta$ to the robot hand, $\mathbf v^{r}_{f}$ is the corresponding vector of the robot hand with configuration $\mathbf q^{\mathrm{hand}}_t$, and the second term, weighted by $\lambda$, keeps the hand close to its previous configuration.
The solution respects the joint limits and the coupled joints of the Inspire hand.
The 24 hand joint values are appended to the solved body without solving the wrists or the body again.

\subsection{LLM-Based Motion Captioning}
\label{sec:captioning}

Writing three captions for each of 25,992 segments by hand is costly, so we caption with the multimodal LLM gpt-6-luna, which reads renders and measurements of the motion.
Each recording also carries the name it was given at capture, which is sometimes a description of the motion, sometimes a song title, and sometimes a code.
We caption in two stages (Fig.~\ref{fig:caption}).
The observation stage receives three images of a segment.
One is a strip of body renders at up to 14 instants, one shows close-ups of both hands at the same instants, and one shows the path of the pelvis seen from above.
It also receives one table of measurements with a column per instant and the metadata of the take, such as its name and the listed props.
It groups the instants into phases of the motion and returns, for each hand and phase, a hand shape and whether it is salient.
The description stage receives no images.
It receives the observations, the table, and the metadata as text, and writes the three captions of Sec.~\ref{sec:dataset}.
This design answers four failures that we observed.

\noindent\textbf{Hidden fingers.}
A whole-body render cannot show the fingers, and a close-up of the hand alone loses its direction, such as whether the thumb points up or down and where the index finger points.
We therefore render the hands at the same instants as the body, seen from the palm, and add the palm and index-finger directions to the table of measurements.

\noindent\textbf{Images described one by one.}
Early outputs described each image on its own instead of the motion that the images form.
For an arm that swings while the person walks forward, they wrote that the person lowers the arm.
The observation stage therefore first groups the images into phases.

\noindent\textbf{Misleading take names.}
The LLM copies the take name even when it does not match the motion or is the title of a song.
The observation stage therefore first judges how the name relates to the observed motion, and the description stage uses the name only as far as that judgment allows.

\noindent\textbf{Swapped sides.}
An LLM asked to review captions repeats the left and right confusions of the LLM that wrote them.
The renders therefore color the left hand blue and the right hand red, and a rule-based checker validates each output.
It checks that every hand side it names agrees with the observation, and it checks the length, negations, gendered words, and copies of the take name.
An output that fails is requested again together with the rejected output.
We sampled 200 captions and checked them by hand.

\section{Experiments}
\label{sec:exp}

\newcommand{\figtexttomotion}{%
\begin{figure}[t]
\centering
\includegraphics[width=\linewidth]{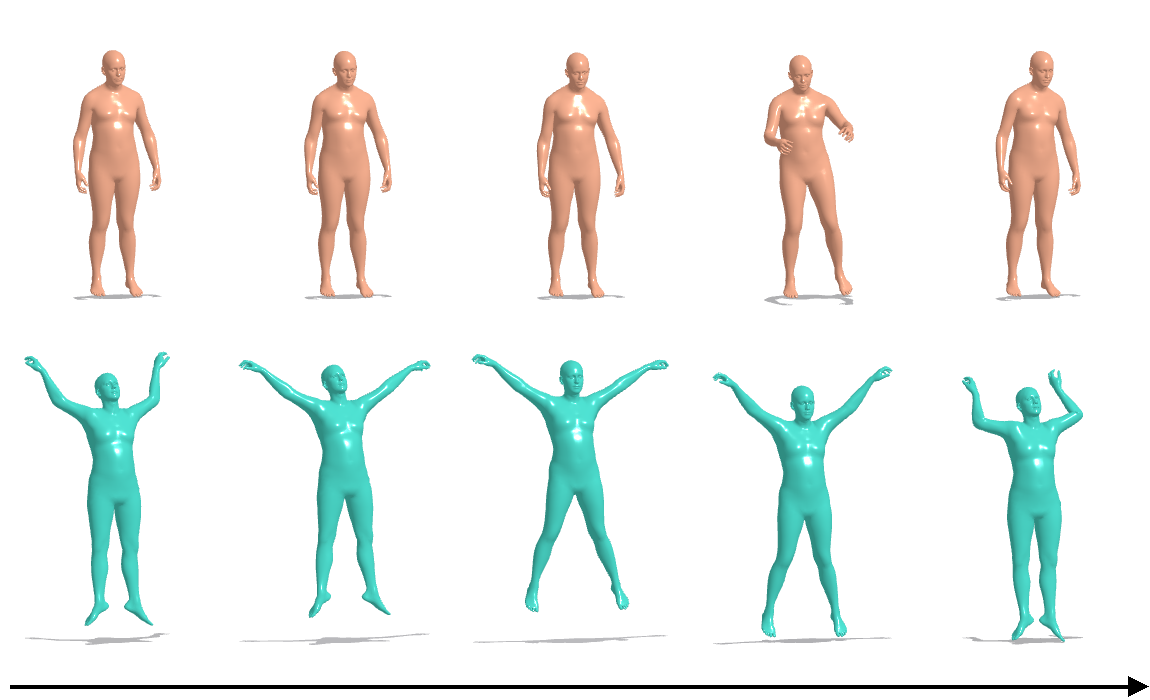}\\[-0.7ex]
{\small Time}
\caption{\textbf{Text-to-motion generation with T2M-GPT.} \legenddot{bodyhml}:~trained on \mbox{HumanML3D} (top). \legenddot{bodymotif}:~trained on MOTIF (bottom). Prompt: ``A person sways, bounces through the knees, and sweeps both arms overhead.''}
\label{fig:t2m}
\end{figure}}

We evaluate MOTIF in three parts.
We compare its motion and captions with existing datasets (Sec.~\ref{sec:exp-datasets}), evaluate rotation repair and retargeting (Sec.~\ref{sec:exp-steps}), and test MOTIF in two applications, text-to-motion generation and humanoid motion tracking (Sec.~\ref{sec:exp-apps}).
In every table, the best value of each column marked with an arrow is in bold.

\subsection{Comparison with Existing Datasets}
\label{sec:exp-datasets}

\noindent\textbf{Metrics.}
We use four metrics on motion and two on captions.
Finger motion counts the hours of clips in which a hand changes shape by at least 12$^\circ$ within one second for at least one second.
Floating, the share of frames in which the lowest joint stays more than 5\,cm above a floor estimated per clip for at least 0.5\,s, measures an artifact of the body.
Jitter, the amplitude of finger rotation above 8\,Hz, measures an artifact of the fingers.
APD, the average distance between pairs of poses, measures diversity on 15 body joints rebuilt on one skeleton relative to the pelvis, and on finger joint positions of one neutral hand relative to the wrist, in cm for both.
Hand-shape captions is the share of captioned hours whose captions contain a hand-shape word, such as point, fist, or thumb.
Unique texts is the number of different caption strings, given in Table~\ref{tab:datasets} as a count and in Table~\ref{tab:captions} as a share of all captions.
We convert all datasets to one body skeleton and one hand representation.
The body is measured on motion that carries text, as in Table~\ref{tab:datasets}, and the fingers on the finger motion that each dataset provides, since GRAB and OakInk2 are not selected by captions.

\noindent\textbf{Finger motion and hand-shape captions.}
Among the motion capture datasets in Table~\ref{tab:datasets}, MOTIF has the most hours of finger motion and the largest share of hand-shape captions.
\mbox{Motion-X++} has slightly more of both, with hands estimated from video (Table~\ref{tab:datasets}).

\noindent\textbf{Body quality and diversity.}
MOTIF's body floats as rarely as \mbox{BONES-SEED}'s and less often than \mbox{HumanML3D}'s (Table~\ref{tab:body}).
Its arms are the most varied of the four datasets, and its whole body is more varied than \mbox{HumanML3D}'s and \mbox{BONES-SEED}'s.
\mbox{Motion-X++} varies more over the whole body, and its video estimates float in 15.5\% of frames.

\noindent\textbf{Finger quality and diversity.}
GRAB and OakInk2 were built to capture the hands during object manipulation, and they set the reference for finger motion.
MOTIF's fingers jitter by 0.27$^\circ$, more than theirs (0.18$^\circ$ and 0.07$^\circ$) and less than one fifth as much as those of \mbox{Motion-X++} (Table~\ref{tab:fingers}).
MOTIF's finger APD is at the level of theirs, and MOTIF also covers activities such as locomotion and dance.

\noindent\textbf{Captions.}
MOTIF's captions rarely repeat, as in \mbox{HumanML3D}, and they name a hand shape far more often (Table~\ref{tab:captions}).
The hand-shape captions of \mbox{BONES-SEED} describe fingers that keep one fixed pose, whereas MOTIF's are written from close-up renders and measured finger directions.

\subsection{Rotation Repair and Retargeting}
\label{sec:exp-steps}

\noindent\textbf{Rotation repair before retargeting.}
Errors in the SMPL-X motion pass into every retarget.
The captured motion has no ground truth to compare the input with.
We therefore retarget every version of the input with the same GMR settings and vary only the input.
We compare the uncorrected input, temporal SLERP, which fills flagged spans of up to 15 frames from their neighboring rotations, NRDF~\cite{nrdf}, which projects joint rotations with a learned pose prior, and our rotation repair.
We use the 786 clips whose SMPL-X input at least one repair variant changes and count joint jumps, steps of more than 90$^\circ$ between adjacent frames in an actuated robot joint.
On these clips, rotation repair lowers the rate of joint jumps by 65\% and lowers the jerk the most (Table~\ref{tab:repair}).

\noindent\textbf{Retargeting over whole clips.}
Our retargeting keeps the position and orientation targets of GMR, starts each clip from a T-pose continuation, and keeps each frame close to the previous one (Sec.~\ref{sec:retarget}).
Table~\ref{tab:retarget} compares the three released retargets over whole clips, all computed from the repaired SMPL-X.
Ours keeps the horizontal root path, the heading, the wrist, and the other links closest to the human.
OmniRetarget, which matches positions, has the lowest joint position error, foot skating, and jerk, but leaves a wrist orientation error of 48$^\circ$.
The hand joints, solved separately (Sec.~\ref{sec:retarget}), stay within their limits in every frame of the released retargets.

\noindent\textbf{Retargeting at the first frame.}
Table~\ref{tab:firstframe} measures the first retargeted frame of every clip against the mapped SMPL-X pose, where the heading and link errors of GMR already appear.
We compare with GMR, which repeats its first solve five times, with OmniRetarget~\cite{omniretarget}, run in Holosoma~\cite{holosoma}, and with a GMR baseline that tries 64 initial configurations with the same objective.
The T-pose continuation gives the lowest orientation errors, below those of the 64 starts.
Initializing a clip and solving its first five frames takes 0.175\,s on average over 1,000 clips, one tenth of the time of the 64-start search.

\subsection{Applications}
\label{sec:exp-apps}

We demonstrate quality of MOTIF with two applications. 
First, we train text-to-motion model which generate 3D human motion with given text. 
Second, with retargeted humanoid motion, we train a policy to track a given reference motion.
Because we release all motion format including bvh, smplx, and robot, our data can be used for both computer animation and humanoid robot.

\noindent\textbf{Text-to-motion.}
We train the same T2M-GPT~\cite{t2mgpt}, in the \mbox{HumanML3D} body representation and with a shared motion tokenizer, once on the \mbox{HumanML3D} training split and once on the MOTIF training split, and prompt both with a caption from the MOTIF test split.
As shown in Fig.~\ref{fig:t2m}, the model trained on MOTIF sweeps both arms overhead as the caption asks, while the model trained on \mbox{HumanML3D} stands with its arms down.

\noindent\textbf{Motion tracking.}
We compare a public checkpoint trained on LAFAN1~\cite{lafan1} from a public repository~\cite{supermimiccode}, the released SONIC tracker~\cite{sonic}, and our tracker, trained with SuperMimic~\cite{supermimic} on our G1 retargets of MOTIF alone.
All run in Isaac Lab on 1,000 MOTIF clips drawn from our tracker's training pool and on 5,000 rollouts over 4,809 \mbox{BONES-SEED} clips without props, which our tracker has never seen.
A rollout completes when the robot reaches the last frame within the pelvis height and tilt limits, and its return is normalized by the maximum return.
As shown in Table~\ref{tab:tracking}, the existing trackers complete over 95\% of \mbox{BONES-SEED} rollouts but fewer than two thirds of MOTIF clips.
Our tracker, trained on MOTIF alone, completes 98.2\% of rollouts on the unseen \mbox{BONES-SEED} clips, on par with them.

\section{Conclusion}
\label{sec:conclusion}

We introduced MOTIF, a whole-body motion capture dataset that pairs language captions with finger motion captured by optical markers, released at every stage from BVH through SMPL-X to a Unitree G1 humanoid with dexterous hands.
Each conversion needed its own solution.
Rotation repair based on other clips lowers the rate of joint jumps that reach the robot, our retargeting keeps the wrist orientation closest to the human, and the captioning stage renders both hands in close-up and checks every hand side it names against its observation.
MOTIF's body floats as rarely as that of \mbox{BONES-SEED}, and its arms are the most varied among the datasets we compare.
Its fingers jitter less than one fifth as much as those of \mbox{Motion-X++}, estimated from video.
Our applications use body motion only.
Future work includes generating finger motion from language, tracking it with the robot's hands, and capturing the geometry of the objects and scenes in the captured motion.

{\small
\bibliographystyle{ieeenat_fullname}
\bibliography{references}
}
\end{document}